# Pseudo-depth-assisted medical image segmentation via branch-specific and shared expert adaptation

Xuanyu Hu
University of Edinburgh

Abstract：Variations in lesion size and shape, together with poorly defined boundaries, complicate medical image segmentation. We propose a framework that processes each original image and its offline-generated pseudo-depth map in separate branches with a shared, frozen DINOv2 encoder. Image-level sparse routing selects from branch-specific multilayer perceptron experts and shared spatial experts with parallel paths for residual feature adaptation. At each scale, spectral correlations determine the channel weights for bidirectional feature fusion. A U-shaped decoder generates the segmentation output. We conducted comparative and ablation experiments on the ISIC 2018 skin lesion segmentation dataset. Supplementary evaluations covered breast lesion segmentation in ultrasound images and endoscopic polyp segmentation. Binary foreground segmentation on a compiled CT dataset was evaluated as an exploratory task. For each task, we report the mean and sample standard deviation across three independent training runs with fixed data splits. On the fixed ISIC 2018 evaluation set, the method achieved a Dice similarity coefficient of $(89.74 \pm 0.32)\%$ and a 95th-percentile Hausdorff distance (HD95) of $(20.39 \pm 0.75)$ pixels. Compared with the 2D nnU-Net configuration evaluated in this study, the mean Dice score was 1.19 percentage points higher and the mean HD95 was 3.71 pixels lower. These results support the use of image-derived pseudo-depth as an auxiliary representation for skin lesion segmentation without acquiring separate depth measurements.

# 1. Introduction

Accurate localization of target regions and delineation of their boundaries remain challenging in automated segmentation of dermoscopic, ultrasound, computed tomography (CT), and endoscopic images. Even with established segmentation pipelines such as nnU-Net, low contrast between lesions and the background can obscure lesion boundaries. Variations in lesion size and shape make it difficult to segment small targets and delineate irregular contours. Noise and complex backgrounds interfere with local feature extraction, and differences in image appearance across modalities limit direct model transfer [1,2]. These challenges motivate models that capture global semantics and local structure while adapting to the characteristics of their inputs.

Vision foundation models provide pretrained representations for medical image segmentation. DINOv2 uses large-scale self-supervised learning to obtain visual features suitable for image-level and pixel-level tasks [3]. MedSAM and MedicalSAMAdapter adapt general-purpose segmentation models to medical images through training on medical data and the use of adapter modules, respectively [2,4]. U-DFA incorporates spatial features into a frozen DINOv2 encoder for medical image segmentation [5].

Pseudo-depth derived from the original image can serve as an auxiliary input. Depth Anything V2 estimates depth from a single image [6], and Polyp-DAM uses a frozen Depth Anything model to generate depth maps for polyp segmentation [7]. These estimates reflect both the original image and priors learned during pretraining. In this study, we use pseudo-depth solely as an auxiliary representation for segmentation.

The original image and its pseudo-depth map share a source but encode it differently, and the pseudo-depth map can contain estimation errors. Jointly processing the two inputs therefore requires accounting for differences between the branches and making use of their common spatial structure. $M^4$-SAM uses modality-specific and shared experts for RGB-D video salient object detection [8], and HFF-Net combines frequency-domain decomposition with cross-attention for brain tumor segmentation [9]. These designs inform our approach, which combines branch-specific transformations with shared spatial processing within a frozen backbone and uses correlations between the two representations to guide feature interaction.

We propose a pseudo-depth-assisted medical image segmentation framework via branch-specific and shared expert adaptation. Two branches process the original image and its pseudo-depth map generated by Depth Anything V2, respectively, using a shared, frozen DINOv2 encoder. Image-level sparse routing selects trainable experts for residual feature adaptation. Branch-specific multilayer perceptron (MLP) experts learn channel transformations tailored to each input representation. Shared spatial experts incorporate deformable convolution, Haar wavelet processing, and spatial attention, with each expert reusing its parameters across the two branches. At each scale, spectral correlations determine cross-branch channel weights for bidirectional feature fusion. A U-shaped decoder generates the segmentation output from the fused features.

We used skin lesion segmentation on ISIC 2018 as the primary task for comparisons with representative methods and ablation studies of the core components. Supplementary evaluations covered breast lesion segmentation in ultrasound images and endoscopic polyp segmentation. Binary foreground segmentation on a compiled CT dataset was evaluated as an exploratory task. Models were trained separately for each task and assessed on the corresponding evaluation sets.

### Contributions

1.We develop an expert adaptation architecture for the original image and its pseudo-depth map. The adaptation modules combine branch-specific MLP experts and shared spatial experts with parallel paths within the frozen encoder, using image-level sparse routing to select experts for each branch.

2.We design a bidirectional channel fusion module based on spectral correlations. The module estimates cross-branch channel relationships at corresponding scales and aggregates the two branches’ features for segmentation decoding.

3.We conduct the primary comparative and ablation experiments on ISIC 2018 and supplementary evaluations on additional datasets. We assess performance in terms of region overlap, boundary error, and variation across independent training runs.

## 2. Related work

### 2.1. Foundation models and expert adaptation for medical image segmentation

The effectiveness of foundation models for medical image segmentation depends on how well their pretrained representations match the characteristics of the imaging modality and the requirements of the target task. Yan et al. introduced PanDerm, which uses self-supervised pretraining on dermatological images from multiple modalities to learn domain-specific representations for downstream tasks such as lesion segmentation [10]. To adapt a pretrained 2D model for 3D tumor segmentation, Gong et al. developed 3DSAM-adapter, which introduces lightweight spatial adapters while keeping most pretrained parameters frozen [11]. Zhang et al. incorporated a Contextual Mixture of Adapter Experts (ConMoAE) into MedSegX and evaluated its segmentation performance and generalization across organs and imaging modalities [12].

U-DFA uses a Local-Global Fusion Adapter to introduce spatial features extracted by a parallel convolutional neural network (CNN) into frozen DINOv2 encoder blocks [5]. $M^4$-SAM organizes the convolutional experts in the low-rank adaptation (LoRA) branches of SAM2 into modality-specific groups and a fusion group shared by the RGB and depth streams [8].

Our framework processes the original image and its pseudo-depth map in separate branches and routes features to experts independently for each branch before every frozen DINOv2 encoder block. Branch-specific MLP experts adapt the channel features of their respective branches, and shared spatial experts reuse their parameters across both branches.

### 2.2 Pseudo-depth-assisted image segmentation

Pseudo-depth inferred from the original image by a depth estimation model provides an alternative representation of structural cues. Shankaranarayana et al. estimated depth from a single fundus image and used the resulting depth map together with the color image to segment the optic disc and optic cup [13]. Duan et al. proposed SATNet, which uses Depth Anything to generate pseudo-depth maps and applies decoupled attention to fuse features from the original image and its depth map for salient object detection [14]. Li et al. used pseudo-depth as an auxiliary input during training for semi-supervised polyp segmentation. They used cross-branch mutual learning to transfer auxiliary information to the branch that processes the original image. Their model requires only the original image at inference [15]. These studies illustrate different uses of estimated depth, whose effectiveness still needs to be evaluated for each medical imaging task.

Our framework uses the original image and its offline-generated pseudo-depth map during both training and inference. We study how to adapt and fuse these two representations of the same image. To assess the incremental contribution of pseudo-depth, we compare two input configurations within the same dual-branch architecture. In one configuration, both branches receive the original image. In the other, one branch receives the original image and the other receives its pseudo-depth map.

## 2.3. Cross-branch feature fusion

Cross-branch feature fusion uses relationships between features to guide information exchange across branches. Zhang et al. proposed CMX, which uses cross-modal feature rectification to refine both representations before fusing them through long-range contextual interactions [16]. For white-light and narrow-band endoscopic images, Wu et al. combined multiscale distribution alignment and progressive feature disentanglement to integrate the two representations for laryngopharyngeal tumor segmentation [17]. Ren et al. proposed $F^2HI$, which exploits complementary high- and low-frequency components and uses cross-attention to model interactions between RGB and depth features in the frequency domain [18].

At each scale, our fusion module estimates cross-branch channel weights from spectral correlations between the original image and pseudo-depth features. These weights guide bidirectional feature aggregation. Section 3.4 describes how the weights are computed.

# 3. Methods

## 3.1. Overall architecture and pseudo-depth input preparation

The framework uses a shared encoder with branch-specific and shared expert adaptation to extract features from the original medical image and its pseudo-depth map. It then fuses the features at multiple scales and uses a U-shaped decoder to produce the segmentation prediction.Figure 1 shows the proposed framework for pseudo-depth-assisted medical image segmentation.

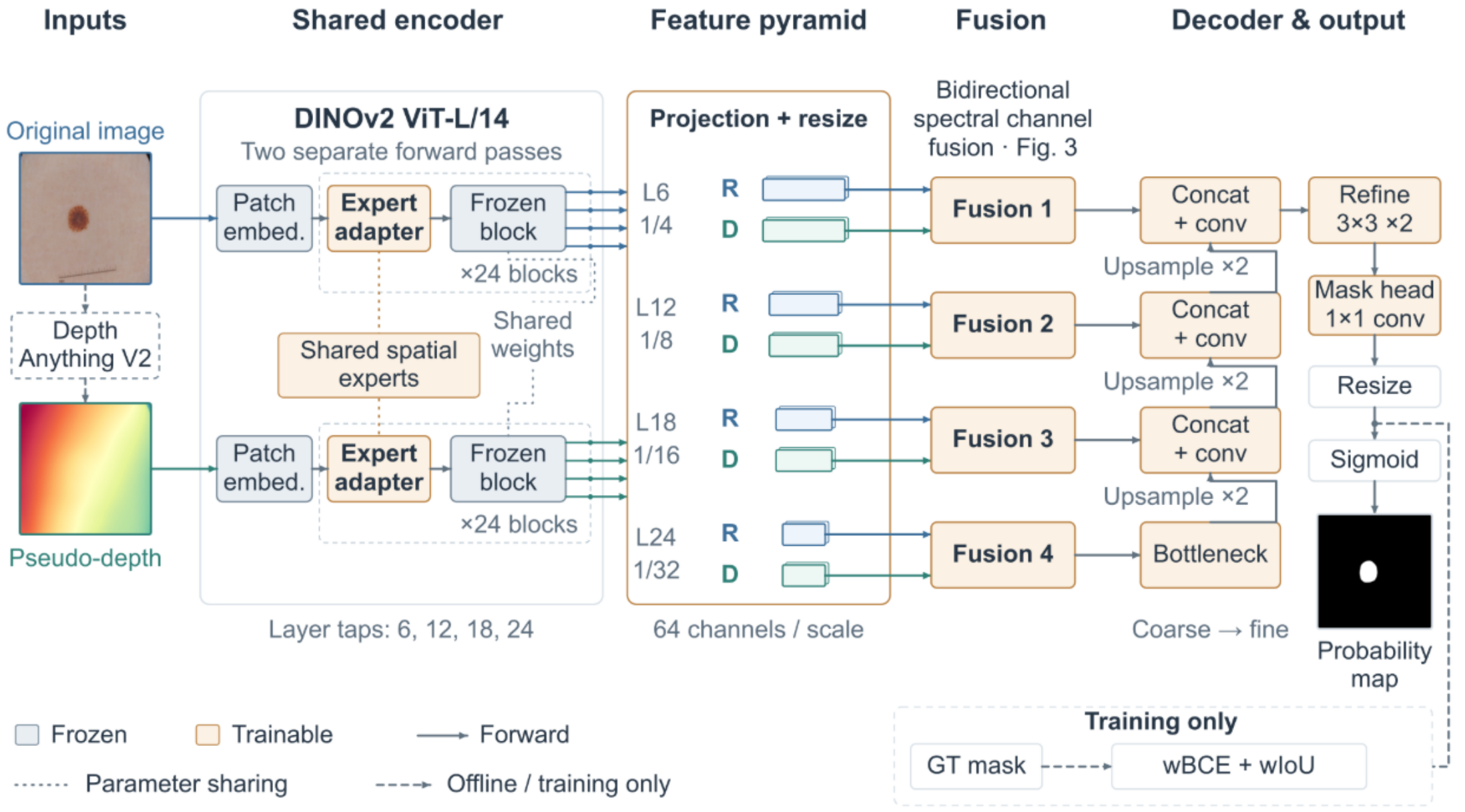

Fig. 1. Overall architecture of the proposed framework.

We use Depth Anything V2 to generate a pseudo-depth map offline from each original image. The maps are saved as image files and loaded during both training and inference. The generated values serve solely as an auxiliary representation for segmentation. The depth estimation model operates independently of the segmentation network, and its parameters remain fixed during segmentation training.

We load both the original image and the saved pseudo-depth map as three-channel images. During training, we apply the same random flips and right-angle rotations to both inputs and their corresponding segmentation mask. We then resize the inputs to a common spatial size using bilinear interpolation and resize the mask using nearest-neighbor interpolation to preserve spatial correspondence. Before encoding, we scale the pixel values of both inputs to [0, 1] and standardize each channel separately. Section 4.2 specifies the input size, standardization parameters, and augmentation settings.

We use DINOv2 ViT-L/14 [3] as the shared encoder. The original image and the pseudo-depth map undergo separate forward passes with the same backbone parameters. Before each Transformer encoder block, an adapter uses image-level features to select from branch-specific experts and shared spatial experts through image-level sparse routing. The adapter adds a weighted sum of the selected experts’ outputs to the input features as a residual update. Branch-specific experts serve their respective branches, and each shared spatial expert reuses its parameters across both branches. During training, we keep the pretrained DINOv2 parameters frozen and optimize the added adapters, feature projection modules, fusion modules, and decoder.

We extract features from four selected encoder layers in each branch. Channel projection and spatial resampling produce a four-level feature pyramid for each branch. At corresponding scales, the two branches’ features are combined through bidirectional channel fusion based on spectral correlations. The U-shaped decoder progressively restores spatial resolution and produces a segmentation prediction at the input resolution of the segmentation network. We use binary segmentation masks to supervise training. Sections 3.2–3.5 describe the encoder and multiscale feature construction, expert adaptation, cross-branch feature fusion, and the decoder and training objective, respectively.

## 3.2. Frozen DINOv2 encoder and multiscale feature construction

We use DINOv2 ViT-L/14 [3] as the shared encoder and keep its pretrained parameters frozen. The expert adapters described in Section 3.3 provide task-specific feature adaptation. The encoder comprises 24 Transformer blocks, with a patch size of $14 \times 14$ pixels and a feature dimension of 1024. Before encoding, we resize each input using bilinear interpolation. We set its height and width independently to the smallest multiple of 14 that is at least as large as the corresponding original dimension, allowing the encoder to partition the entire input into complete patches.

We apply layer normalization to the outputs of encoder blocks 6, 12, 18, and 24. We retain only the patch tokens and reshape them into 2D feature maps according to their positions in the patch grid. For a segmentation network input of $384 \times 384$ pixels, the input to the encoder is resized to $392 \times 392$ pixels. Each selected block therefore provides a feature map with 1024 channels on a $28 \times 28$ grid. These feature maps represent different encoder depths at the same spatial resolution.

Each selected layer has its own projection module, which consists of a $3 \times 3$ convolution followed by group normalization and a Gaussian error linear unit (GELU) activation. The projection reduces the channel dimension from 1024 to 64. At each selected layer, the original image and pseudo-depth branches share the projection parameters, yielding matching channel dimensions for feature fusion.

We then resample the projected feature maps using bilinear interpolation. From the shallowest to the deepest selected layer, we apply scale factors of 1/4, 1/8, 1/16, and 1/32 to both the height and width of the segmentation network input to determine the target spatial sizes. For a $384 \times 384$ input, the resulting feature maps measure $96 \times 96$, $48 \times 48$, $24 \times 24$, and $12 \times 12$, respectively. Each branch thus produces a four-level feature pyramid with 64 channels per level. Feature maps at corresponding levels are passed to the fusion stage described in Section 3.4.

## 3.3. Adaptation with branch-specific experts and shared spatial experts

We insert an expert adapter before each Transformer encoder block to adapt the features of each branch while keeping the backbone frozen. As shown in Fig. 2, each adapter consists of branch-specific MLP experts, shared spatial experts, and a separate router for each branch.

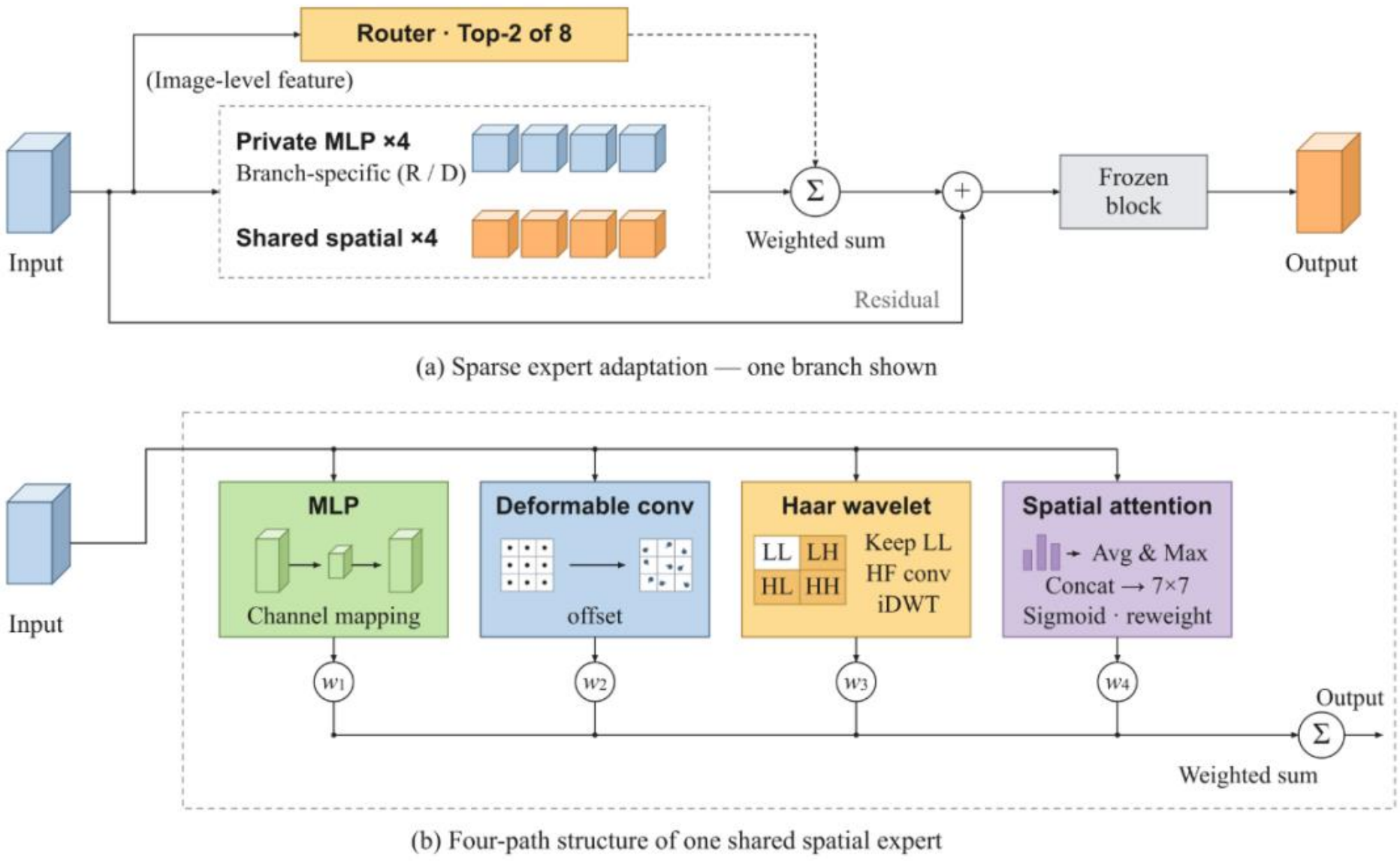

Fig. 2. Adaptation with branch-specific experts and shared spatial experts.

Each encoder layer contains four experts specific to the original image branch, four specific to the pseudo-depth branch, and four shared spatial experts. The router for each branch selects from eight candidates, comprising its four branch-specific experts and the four shared spatial experts. The two branches use separate parameters for their branch-specific experts and routers. Each shared spatial expert uses the same parameters in both branches. Each encoder layer has its own learnable expert and router parameters. Each branch-specific MLP projects the feature dimension from 1024 to a bottleneck dimension of 32 and then back to 1024. A GELU activation follows each linear transformation.

The four shared spatial experts follow the same architecture, each with its own parameters. Each expert has four parallel paths for MLP-based channel mapping, deformable convolution, Haar wavelet processing, and spatial attention. The three spatial paths reshape the patch features into a 2D grid, process them in a 32-channel bottleneck, and then restore the original channel dimension. The deformable convolution path learns offsets for the convolutional sampling locations [19]. The Haar wavelet path retains the low-frequency component, applies convolutional filtering separately to the three directional high-frequency subbands, and reconstructs the features using the inverse wavelet transform.

The spatial attention path computes the mean and maximum across channels at each spatial location and concatenates the two response maps. A $7 \times 7$ convolution followed by a sigmoid activation generates a spatial weight map that reweights the features at the corresponding locations [20]. Each shared expert multiplies each of its four path outputs by a learnable scalar and sums the weighted outputs to obtain its feature correction. The scalar coefficients are learned within each expert, and the router has its own learnable parameters for computing the expert combination weights.

For each image, the adapter adds the weighted sum of the selected expert outputs to the input features before passing the result to the frozen Transformer block.

$$F_{out}=T\left(F_{in}+\sum_{j□S}\alpha_j E_j(F_{in})\right)$$

Here, $F_{in}$ denotes the input features of the current branch at the encoder layer, and $F_{out}$ denotes the output of the frozen Transformer block $T$.The set $S$ contains the indices of the two experts selected by the router, and $E_j$ denotes the $j$th expert in the candidate set for the current branch. The combination weight $\alpha_j$ is obtained by applying softmax over the router scores of the two selected experts. The two branches apply this transformation separately and reuse the parameters of the shared spatial experts. Direct aggregation of features across branches takes place in the fusion stage described in Section 3.4.

## 3.4. Bidirectional channel fusion based on spectral correlations

The expert adapters adjust the features of the two branches separately. The fusion module then establishes direct interactions between the branches at corresponding scales. In each direction, it computes channel weights from spectral correlations between the queries of one branch and the keys of the other. These weights are used to aggregate the value features from the branch that supplies the keys. The two directions together form a joint representation for the segmentation decoder. Figure 3 illustrates the fusion process at a single scale.

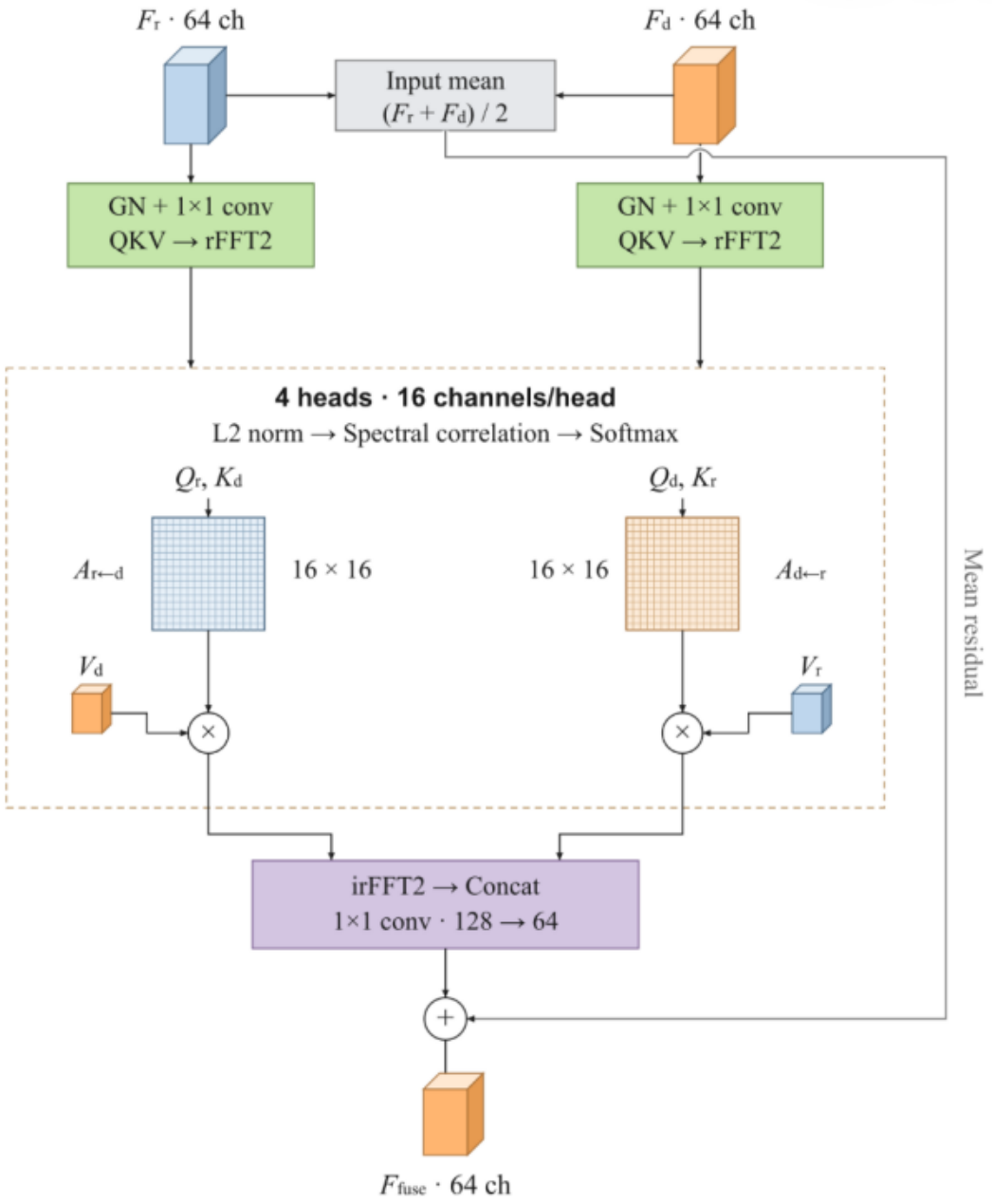

Fig. 3. Bidirectional channel fusion based on spectral correlations.

At a given scale, let $F_r$ and $F_d$ denote the input features of the original image and pseudo-depth branches, respectively. Each feature map has 64 channels. In each branch, we apply group normalization followed by a branch-specific $1×1$ convolution to generate the query, key, and value features. We transform these features using a 2D real fast Fourier transform(rFFT2) with orthonormal scaling. We then split the channels into four attention heads, with 16 channels per head.

Within each head, we flatten the one-sided spectra retained by rFFT2 along the frequency dimension and apply $\ell_2$ normalization to the query and key spectra along that dimension. We assign equal weights to the retained frequency bins when computing the $\ell_2$ norms and the complex inner product. When queries from the original image branch guide the aggregation of pseudo-depth features, the cross-branch channel weights are given by

$$\mathrm{A}_{\mathrm{r}\leftarrow \mathrm{d}}=\mathrm{Softmax}_{\mathrm{key}}\left(\tau_{\mathrm{r}\leftarrow \mathrm{d}}\mathrm{Re}\left[\widetilde{\mathrm{Q}}_{\mathrm{r}}\widetilde{\mathrm{K}}_{\mathrm{d}}^{\mathrm{H}}\right]\right)$$

Here, $\widetilde{\mathrm{Q}}\mathrm{r}$ and $\widetilde{\mathrm{K}}\mathrm{d}$ denote the normalized query spectrum of the original image branch and the normalized key spectrum of the pseudo-depth branch, respectively. The superscript $\mathrm{H}$ denotes the conjugate transpose, and $\mathrm{Re}$ takes the real part. Each direction and attention head learns its own positive scaling factor, denoted by $\tau_{\mathrm{r}\leftarrow \mathrm{d}}$ for this direction. The rows of the weight matrix correspond to query channels, and the columns correspond to key channels. Softmax normalizes each row over the key channels. The resulting real-valued $16 \times 16$ matrix is applied to all frequency bins retained in the head. The reverse-direction weights $\mathrm{A}_{\mathrm{d}\leftarrow \mathrm{r}}$ are computed in the same way using pseudo-depth queries and original image keys.

In each direction, we use the cross-branch channel weights to aggregate the value spectra from the other branch. We apply the inverse transform to each head and concatenate the four head outputs to obtain the spatial features $\mathrm{U}_{\mathrm{r}\leftarrow \mathrm{d}}$ and $\mathrm{U}_{\mathrm{d}\leftarrow \mathrm{r}}$.

$$\mathrm{U}_{\mathrm{r}\leftarrow \mathrm{d}}\quad=\mathrm{Concat}_{\mathrm{h}}\left[\mathrm{irFFT2}\left(\mathrm{Ar}\leftarrow \mathrm{d}^{(\mathrm{h})}\mathrm{V}_{\mathrm{d}}^{(\mathrm{h})}\right)\right]$$

$$\mathrm{U}_{\mathrm{d}\leftarrow \mathrm{r}}=\mathrm{Concat}_{\mathrm{h}}\left[\mathrm{irFFT2}\left(\mathrm{Ad}\leftarrow \mathrm{r}^{(\mathrm{h})}\mathrm{V}_{\mathrm{r}}^{(\mathrm{h})}\right)\right]$$

The superscript $(\mathrm{h})$ indexes the attention heads, with (h=1,2,3,4). The terms $\mathrm{V}_{\mathrm{r}}^{(\mathrm{h})}$ and $\mathrm{V}_{\mathrm{d}}^{(\mathrm{h})}$ denote the value spectra of the corresponding branches in head $\mathrm{h}$.We reshape each aggregated spectrum to its 2D frequency grid and apply $\mathrm{irFFT2}$ using the spatial dimensions of the current scale. The operator $\mathrm{Concat}_{\mathrm{h}}$ concatenates the four head outputs along the channel dimension. Each direction thus yields a spatial feature map with 64 channels.

Finally, we concatenate the spatial features from the two directions along the channel dimension and use a $1 \times 1$ convolution to reduce the channel count from 128 to 64. We add the result to the element-wise mean of the two input feature maps to obtain the fused output.

$$\mathrm{F}_{\mathrm{fuse}}=\frac{\mathrm{F}_{\mathrm{r}}+\mathrm{F}_{\mathrm{d}}}{2}+\mathrm{Conv}_{1\times 1}\left(\mathrm{Concat}\left[\mathrm{U}_{\mathrm{r}\leftarrow \mathrm{d}},\mathrm{U}_{\mathrm{d}\leftarrow \mathrm{r}}\right]\right)$$

Each of the four scales uses a fusion module with its own parameters. The fused feature map at each scale has the same spatial dimensions as its inputs. The four fused feature maps are passed to the segmentation decoder described in Section 3.5.

## 3.5. Segmentation decoder and training objective

The U-shaped decoder progressively integrates the four levels of fused features obtained in Section 3.4. It first applies two $3 \times 3$ convolutions to the deepest fused feature map, at 1/32 of the segmentation network input resolution. The decoder then uses bilinear interpolation to upsample the features successively to 1/16, 1/8, and 1/4 of the input resolution. At each stage, it concatenates the upsampled features with the fused features at the corresponding scale along the channel dimension and applies two $3 \times 3$ convolutions to produce a 64-channel output. Each $3 \times 3$ convolution in the decoder is followed by group normalization with eight groups and a GELU activation. Figure 1 shows the connections between decoder stages.

After integrating features at the 1/4 scale, the decoder applies two additional $3 \times 3$ convolutions to reduce the channel count from 64 to 32. A $1 \times 1$ convolution produces a single-channel logit map, which is resized to the segmentation network input resolution using bilinear interpolation. We apply training supervision to this final output.

The training objective combines weighted binary cross-entropy (wBCE) and a weighted intersection over union (wIoU) loss to penalize pixel-level classification errors and encourage regional overlap, respectively. For each image, we sum the two losses with equal weights and then average over the batch.

$$L = \frac{1}{B} \sum_{b=1}^{B} \left( L_{\mathrm{wBCE}}^{(b)} + L_{\mathrm{wIoU}}^{(b)} \right)$$

Here, $B$ is the batch size, and the superscript $b$ indexes the images in the batch. For a single image, $y_i$ denotes the binary label at pixel $i$, and $p_i$ denotes the foreground probability obtained by applying the sigmoid function to the predicted logit. Both loss terms use the same pixel weights derived from the training mask.

$$\mathrm{w}_{\mathrm{i}} = 1 + 5 \left| \left[ \mathrm{AvgPool}_{31 \times 31}(\mathrm{y}) \right]_{\mathrm{i}} - \mathrm{y}_{\mathrm{i}} \right|$$

The average pooling operation uses a $31 \times 31$ window, a stride of 1, and zero padding of 15 pixels. The pixel weight increases with the absolute difference between the pixel label and the average label in its neighborhood. This gives greater weight to locations with pronounced local label changes, such as foreground–background boundaries. The per-image wBCE and wIoU losses use these weights.

$$L_{\mathrm{wBCE}} = -\frac{\sum_i w_i \left[ y_i \log p_i + (1 - y_i) \log(1 - p_i) \right]}{\sum_i w_i}$$

$$L_{\mathrm{wIoU}} = 1 - \frac{\sum_i w_i \, p_i y_i + 1}{\sum_i w_i \left( p_i + y_i - p_i y_i \right) + 1}$$

The sums extend over all pixels in a single image, and the constant 1 in the numerator and denominator of the wIoU term provides smoothing. During training, we use the numerically stable BCEWithLogits operation to compute pixel-level classification losses directly from the logits. We multiply these losses by the pixel weights and divide their sum by the sum of the weights, which is equivalent to the wBCE expression above. The wIoU term uses the corresponding continuous foreground probabilities from the sigmoid function. Section 4.2 specifies the optimizer and training settings.

# 4. Experiments and results

## 4.1. Datasets and data splits

Skin lesion segmentation on ISIC 2018 was the primary task. Supplementary experiments evaluated breast lesion segmentation in ultrasound images, endoscopic polyp segmentation, and exploratory binary foreground segmentation on a compiled CT dataset. For each task, we divided the initial training pool into fixed training and validation subsets and reserved the predefined evaluation set for final assessment. All methods and random seeds within a task used the same split assignments. Each original image, its binary segmentation mask, and its offline-generated pseudo-depth map were assigned to the same split. Sample counts refer to image–mask records. Pseudo-depth maps and augmented images were treated as derivatives of their source records.

**Table 1. Data types and fixed splits for the four segmentation tasks.**

| Task | Data type | Initial training pool (records) | Fixed evaluation set (records) | Split protocol |
|---|---|---|---|---|
| Skin lesions | Preprocessed ISIC 2018 images | 1886 | 808 | Existing outer split, 80:20 training/validation |
| Breast ultrasound lesions | BUSI images of benign and malignant lesions | 486 | 159 | Cleaned evaluation set, 80:20 training/validation |
| CT foreground (exploratory) | 2D CT slices and compiled binary masks | 894 | 383 | Approx. 80:20 training/validation by filename prefix group |
| Endoscopic polyps | Colonoscopy images | 1450 | 798 | 80:20 training/validation, five subsets evaluated separately |

For skin lesion segmentation, we used preprocessed data from the ISIC 2018 lesion boundary segmentation task[21]. We retained the outer split of the preprocessed version, which comprised 1,886 images in the initial training pool and 808 images in the fixed evaluation set. This split differs from the official training and test split of the ISIC 2018 Challenge. We divided the 1,886 images into fixed training and validation subsets at an 80:20 ratio. All compared methods and ablation configurations used the same image lists across the three training seeds.

For the breast ultrasound task, we used BUSI images of benign and malignant lesions, treating the annotated lesion regions as foreground [22]. We removed records with conflicting annotations from the original holdout set and deduplicated the remaining images by image content. We also excluded holdout images and samples with conflicting annotations from the original training set. The resulting split comprised 486 images in the initial training pool and 159 in the fixed evaluation set. We divided the training pool into fixed training and validation subsets at an 80:20 ratio and reserved the evaluation set for final assessment.

The exploratory CT experiment used a compiled 2D dataset derived from MedSeg Covid Dataset 1 and the COVID-19 CT Lung and Infection Segmentation Dataset [23,24]. The supplied binary masks served as segmentation targets. Comparison with the source annotations showed that, in the subset we verified, the foreground could represent lung tissue, infection regions, or other imaging findings. We therefore define the task as binary foreground segmentation on the compiled CT dataset and interpret the metrics solely as measures of agreement with the supplied masks.

The CT dataset contained 1,277 2D slices. We retained the existing split of 894 slices in the initial training pool and 383 in the fixed evaluation set. This split grouped slices by filename prefix and assigned each group as a unit. Slices without a usable prefix were assigned to a separate group. Within the initial training pool, we again assigned entire prefix groups to fixed training and validation subsets at an approximate 80:20 ratio. We retained the 125 slices in the initial training pool and the 64 slices in the fixed evaluation set whose masks had empty foregrounds. These counts refer solely to the contents of the compiled masks.

For polyp segmentation, we retained the existing pool of 1,450 training records and five evaluation subsets, taking the PraNet and Kvasir-SEG studies as references for the benchmark setup [25,26]. We divided the initial training pool into fixed training and validation subsets at an 80:20 ratio. The CVC-300, CVC-ClinicDB, CVC-ColonDB, ETIS-LaribPolypDB, and Kvasir evaluation subsets contained 60, 62, 380, 196, and 100 records, respectively. Across the five subsets, the 798 records corresponded to 701 distinct images when duplicates were identified by comparing decoded original images pixel by pixel. We therefore report results separately for each subset.

For each of the four tasks, we checked the training, validation, and evaluation sets for pixel-identical original images that appeared in more than one set and found none. This check covered exact image duplicates only. Independence at the patient, scan volume, or video level requires separate verification. We generated the training and validation split once per task and reused it across all three training seeds to exclude split variation from comparisons across runs.

We selected checkpoints using validation metrics alone and used the fixed evaluation sets to assess the selected models.

## 4.2. Implementation details and evaluation protocol

We implemented the experiments in Python 3.9.13 using PyTorch 2.6.0 and CUDA 12.4. The experiments ran on Windows with an NVIDIA GeForce RTX 4090 Laptop GPU with 24 GB of GPU memory. We used a common training protocol for the proposed method across the four tasks and for the core ablations. Section 4.3 describes the settings for baseline methods that retained their original training procedures.

For each task, we initialized the shared encoder with the official pretrained DINOv2 ViT-L/14 weights. We froze the pretrained parameters and optimized only the added modules involved in producing the final segmentation. Supervision was applied to the final segmentation output. We trained the proposed method and each core ablation configuration in three independent runs using random seeds 42, 123, and 3407. Each run under this protocol completed the full 120 epochs. At the end of each epoch, we computed the Dice score on the fixed validation set. For each run, we selected the checkpoint with the highest validation Dice score and evaluated it on the fixed evaluation set.

We used Adam with a constant learning rate of $5 \times 10^{-5}$, moment decay coefficients of (0.9, 0.999), a numerical stability constant of $10^{-8}$, and zero weight decay. Gradients were left unclipped. The input size was $384 \times 384$ pixels, and the effective batch size was 8. We discarded any incomplete batch at the end of each epoch. Training used FP16 mixed precision, with the combined wBCE and wIoU loss computed in FP32. We used activation recomputation to reduce GPU memory use.

We applied the same horizontal and vertical flips and right-angle rotations to the original image, its pseudo-depth map, and the corresponding segmentation mask. Color, brightness, and contrast perturbations were applied only to the original image. We resized both inputs using bilinear interpolation and the training masks using nearest-neighbor interpolation. After scaling the input pixel values to [0, 1], we standardized both inputs channel by channel using means of (0.485, 0.456, 0.406) and standard deviations of (0.229, 0.224, 0.225). Section 3.5 defines the training loss.

We performed segmentation inference in FP32. To compute Dice, foreground intersection over union (IoU), and mean absolute error (MAE), we first resized the predicted logits to the original dimensions of the reference mask using bilinear interpolation and then applied the sigmoid function. We used the resulting foreground probabilities directly, classifying a pixel as foreground if its probability exceeded 0.5. Dice and foreground IoU were computed from the binary predictions. MAE was computed from the pixelwise absolute differences between the continuous foreground probabilities and the binary labels. Let $P$ and $G$ denote the predicted and reference foreground regions, respectively. At pixel $i$, $p_i$ denotes the foreground probability and $g_i$ the binary reference label. $N$ is the number of pixels in the image.

$$\text{Dice} = \frac{2|P \cap G|}{|P| + |G|}$$

$$\text{IoU} = \frac{|P \cap G|}{|P \cup G|}$$

$$\text{MAE} = \frac{1}{N} \sum_{i=1}^{N} |p_i - g_i|$$

We measured boundary error using the 95th-percentile Hausdorff distance (HD95), computed from the nearest distances between predicted and reference boundaries in both directions. We computed HD95 on a common 384 × 384 grid and reported it in pixels. For the compiled CT dataset, we report only Dice, foreground IoU, and MAE because the dataset includes slices with empty foreground masks and varying foreground definitions.

For each random seed, we computed the metrics per image on the fixed evaluation set and averaged the values across all evaluation images to obtain one score per metric for that run. For each metric, we report the mean and sample standard deviation across the three runs (mean ± SD, $n = 3$). We used a divisor of $n - 1$ for the sample variance, so the SD describes variation across training runs under a fixed data split. For Dice and foreground IoU, we assigned a score of 1 when both foreground regions were empty and 0 when exactly one was empty. Dice and foreground IoU are reported as percentages, and MAE is reported on the [0, 1] scale. We summarize results separately for each task and each of the five polyp evaluation subsets. We set and recorded the seeds to control model initialization, data ordering, and related stochastic operations. CUDA and deformable convolution operations can still be nondeterministic at the bit level.

## 4.3. Comparison with representative methods

For the primary skin lesion segmentation task on ISIC 2018, we compared the proposed method with U-Net [27], a single 2D nnU-Net model [1], TransUNet [28], EGE-UNet [29], and CMUNeXt [30]. These baselines cover conventional convolutional networks, a self-configuring segmentation framework, a hybrid CNN–Transformer architecture, and lightweight segmentation networks. All methods used the fixed training, validation, and evaluation splits described in Section 4.1. Each baseline was trained in three independent runs with random seeds 42, 123, and 3407.

We used a randomly initialized 2D implementation of U-Net adapted for binary segmentation. For TransUNet, we used the official R50-ViT-B/16 implementation with weights pretrained on ImageNet-21k. EGE-UNet is a lightweight network for skin lesion segmentation. It uses Group multi-axis Hadamard Product Attention to extract features along different axes and a Group Aggregation Bridge to fuse features across scales [29]. CMUNeXt is a fully convolutional segmentation network that uses large convolution kernels and inverted bottlenecks to extend the range of feature interactions. Its Skip-Fusion block combines encoder and decoder features [30].

We trained U-Net, TransUNet, EGE-UNet, and CMUNeXt for up to 120 epochs using $384 \times 384$ inputs, an effective batch size of 8, and Adam with a fixed learning rate of $1 \times 10^{-4}$. These four methods used the same combined wBCE and wIoU loss as the proposed method. For each run, we selected the checkpoint with the highest Dice score on the fixed validation set. The proposed method followed the training protocol in Section 4.2.

For nnU-Net, we used the official 2D self-configuring pipeline in version 2.2.1 with nnUNetTrainer_250epochs, retaining its optimizer, loss, and data augmentation. We used the same fixed data splits and three random seeds and selected each run’s checkpoint by its validation Dice score. For each seed, we evaluated the selected 2D model individually, with test-time augmentation disabled. The reported nnU-Net results therefore apply to the 250-epoch configuration used in this study.

**Table 2. Comparison of methods on the primary ISIC 2018 task across three independent training runs (mean ± SD, n = 3).**

| Method | Input | Max. epochs | Dice（%） | Foreground IoU（%） | MAE | HD95（pixel） |
| --- | --- | --- | --- | --- | --- | --- |
| U-Net | Original image | 120 | 85.65±1.01 | 77.31±0.98 | 0.0764±0.0058 | 42.13±1.32 |
| nnU-Net（2D） | Original image | 250 | 88.55±0.43 | 81.03±0.64 | 0.0541±0.0084 | 24.10±0.88 |
| TransUNet | Original image | 120 | 87.91±0.65 | 80.07±0.81 | 0.0633±0.0063 | 25.50±1.08 |
| EGE-UNet | Original image | 120 | 87.46±0.59 | 79.96±0.91 | 0.0645±0.0048 | 25.69±0.99 |
| CMUNeXt | Original image | 120 | 87.92±0.38 | 80.33±0.55 | 0.0604±0.0077 | 26.51±0.98 |
| Proposed method | Original image + pseudo-depth | 120 | 89.74±0.32 | 82.93±0.48 | 0.0447±0.0018 | 20.39±0.75 |

On the fixed ISIC 2018 evaluation set, the proposed method had the highest mean Dice and foreground IoU and the lowest mean MAE and HD95 (Table 2). Compared with nnU-Net, the strongest baseline on this evaluation set, the proposed method had mean Dice and foreground IoU scores 1.19 and 1.90 percentage points higher, respectively. Its mean MAE was 0.0094 lower, and its mean HD95 was 3.71 pixels lower. These differences reflect performance under the evaluated configurations, which varied in pretraining sources, optimization procedures, and maximum training epochs.

For the supplementary breast ultrasound, endoscopic polyp, and compiled CT tasks, we trained the proposed method separately for each task using the protocol in Section 4.2. Each task used three independent runs with random seeds 42, 123, and 3407. We selected the checkpoint with the highest validation Dice score for each run and assessed it on the corresponding fixed evaluation set. Table 3 reports the results, with CT foreground segmentation designated as exploratory.

**Table 3. Performance of the proposed method on supplementary tasks across three independent training runs (mean ± SD, n = 3).**

| Task | Evaluation subset | Max. epochs | Dice（%） | Foreground IoU（%） | MAE | HD95（pixel） |
| --- | --- | --- | --- | --- | --- | --- |
| Breast ultrasound lesions | Fixed evaluation set | 159 | 82.95±0.67 | 75.23±0.79 | 0.0309±0.0028 | 29.56±1.83 |
| Endoscopic polyps | CVC-300 | 60 | 90.96±0.69 | 84.47±0.98 | 0.0051±0.0013 | 14.44±1.92 |
| Endoscopic polyps | CVC-ClinicDB | 62 | 91.06±0.85 | 86.21±0.88 | 0.0092±0.0008 | 15.80±2.00 |
| Endoscopic polyps | CVC-ColonDB | 380 | 80.15±1.13 | 72.71±1.09 | 0.0263±0.0031 | 31.77±2.86 |
| Endoscopic polyps | ETIS-LaribPolypDB | 196 | 80.49±1.01 | 72.52±1.23 | 0.0131±0.0029 | 33.61±2.55 |
| Endoscopic polyps | Kvasir | 100 | 92.06±0.60 | 87.22±0.95 | 0.0209±0.0021 | 23.50±1.60 |
| CT foreground (exploratory) | Fixed evaluation set | 383 | 79.16±0.92 | 71.12±1.28 | 0.0375±0.0034 | — |

The proposed method achieved a Dice score of (82.95 ± 0.67)% on the fixed breast ultrasound evaluation set. Across the five polyp evaluation subsets, mean Dice scores ranged from 80.15% to 92.06%. The Dice scores on Kvasir and CVC-ClinicDB were (92.06 ± 0.60)% and (91.06 ± 0.85)%, respectively. CVC-ColonDB and ETIS-LaribPolypDB had lower mean Dice scores. On the compiled CT dataset, the Dice score was (79.16 ± 0.92)%. This result is exploratory because the foreground definition varies across the supplied masks.

## 4.4. Ablation studies

We compared several ablation configurations with the full model on the fixed ISIC 2018 training, validation, and evaluation splits. The comparisons examined expert organization, trainable parameter count, the pseudo-depth input, and the use of spectral correlations for channel interaction. All configurations started from the same official pretrained DINOv2 backbone, with randomly initialized parameters in the added modules. Each configuration was trained in three independent runs with random seeds 42, 123, and 3407 and a maximum of 120 epochs per run. For each run, we evaluated the checkpoint with the highest validation Dice score on the fixed evaluation set. All configurations followed the training, augmentation, loss, and evaluation settings in Section 4.2 apart from the changes specified below.

The variant without expert adaptation bypassed expert routing and feature correction at each encoder layer. It used the frozen backbone followed by the projection, fusion, and decoding modules. The variant with the original image in both branches used the full architecture and retained the two branch identities. We replaced the pseudo-depth input with a copy of the same original image taken before photometric augmentation and applied synchronized geometric augmentation to the two inputs.

The spatial-domain channel interaction variant used the same normalization, query–key–value projection, bidirectional channel aggregation with four attention heads, output projection, and residual combination as the full model. Within each head, we flattened the queries and keys over their spatial dimensions, applied $\ell_2$ normalization, and computed channel affinities directly in the spatial domain. Each head produced a $16 \times 16$ channel weight matrix and used it to aggregate the spatial value features.

To examine the role of expert organization at a matched parameter count, we introduced a control with separate two-layer bottleneck adapters for the original image and pseudo-depth branches before every Transformer encoder block. Each branch passed its features directly through its own adapter. We adjusted the bottleneck width so that the trainable parameter counts of this control and the full model both rounded to 45.738 million. We also evaluated the two expert types separately. With branch-specific experts only, each router selected the top two of its branch’s four MLP experts. With shared spatial experts only, each branch used its own router to select the top two experts from the same pool of four shared spatial experts.

**Table 4. Core ablations and parameter-matched comparison on ISIC 2018 (mean ± SD, n = 3).**

| Configuration | Trainable parameters (M) | Dice（%） | Foreground IoU（%） | MAE | HD95（pixel） |
| --- | --- | --- | --- | --- | --- |
| No expert adaptation | 2.927 | 88.07±0.77 | 80.21±0.66 | 0.0570±0.0098 | 26.32±0.89 |
| Parameter-matched adapter | 45.738 | 88.52±0.63 | 80.84±0.71 | 0.0514±0.0069 | 23.65±1.08 |
| Branch-specific experts only | 15.9 | 88.90±0.67 | 81.63±0.79 | 0.0484±0.0082 | 22.00±0.99 |
| Shared spatial experts only | 32.7 | 88.79±0.54 | 81.29±0.88 | 0.0488±0.0077 | 22.30±0.94 |
| Original image in both branches | 45.738 | 89.01±0.39 | 81.75±0.54 | 0.0480±0.0032 | 22.57±0.74 |
| Spatial-domain channel interaction | 45.738 | 89.17±0.37 | 81.98±0.53 | 0.0453±0.0024 | 21.54±0.81 |
| Full model | 45.738 | 89.74±0.32 | 82.93±0.48 | 0.0447±0.0018 | 20.39±0.75 |

Note. M denotes millions of parameters. The counts include only trainable parameters that contribute to the final segmentation prediction. Each shared parameter is counted once.

Compared with the variant without expert adaptation, the full model achieved mean Dice and foreground IoU scores that were 1.67 and 2.72 percentage points higher, respectively. Mean MAE decreased from 0.0570 to 0.0447, and mean HD95 decreased from 26.32 to 20.39 pixels. At the matched trainable parameter count of 45.738 million, the full model still exceeded the parameter-matched adapter by 1.22 percentage points in mean Dice and 2.09 percentage points in mean foreground IoU. Mean MAE and HD95 were lower by 0.0067 and 3.26 pixels, respectively.

Compared with the variants using branch-specific experts alone and shared spatial experts alone, the full model had mean Dice scores that were 0.84 and 0.95 percentage points higher, respectively. The corresponding gains in mean foreground IoU were 1.30 and 1.64 percentage points. Mean MAE and HD95 were lower than in both variants. This pattern suggests that the two expert types may play complementary roles in feature adaptation.

Using the same two-branch architecture, replacing the second copy of the original image with its pseudo-depth map increased mean Dice and foreground IoU by 0.73 and 1.18 percentage points, respectively. Mean MAE decreased from 0.0480 to 0.0447, and mean HD95 decreased from 22.57 to 20.39 pixels. With the rest of the fusion architecture matched, computing the channel weights from spectral correlations yielded mean Dice and foreground IoU scores that were 0.57 and 0.95 percentage points higher than those of the spatial-domain channel interaction variant. Mean MAE and HD95 were lower by 0.0006 and 1.15 pixels, respectively.

## 4.5. Qualitative segmentation results and error analysis

Figure 4 shows six samples from the fixed ISIC 2018 evaluation set that vary in lesion area, contour shape, and image contrast. Each row presents the original image, the reference mask, and predictions from six segmentation methods for the same sample. For each method, we generated the predictions using the checkpoint with the highest validation Dice score from the training run with random seed 42.

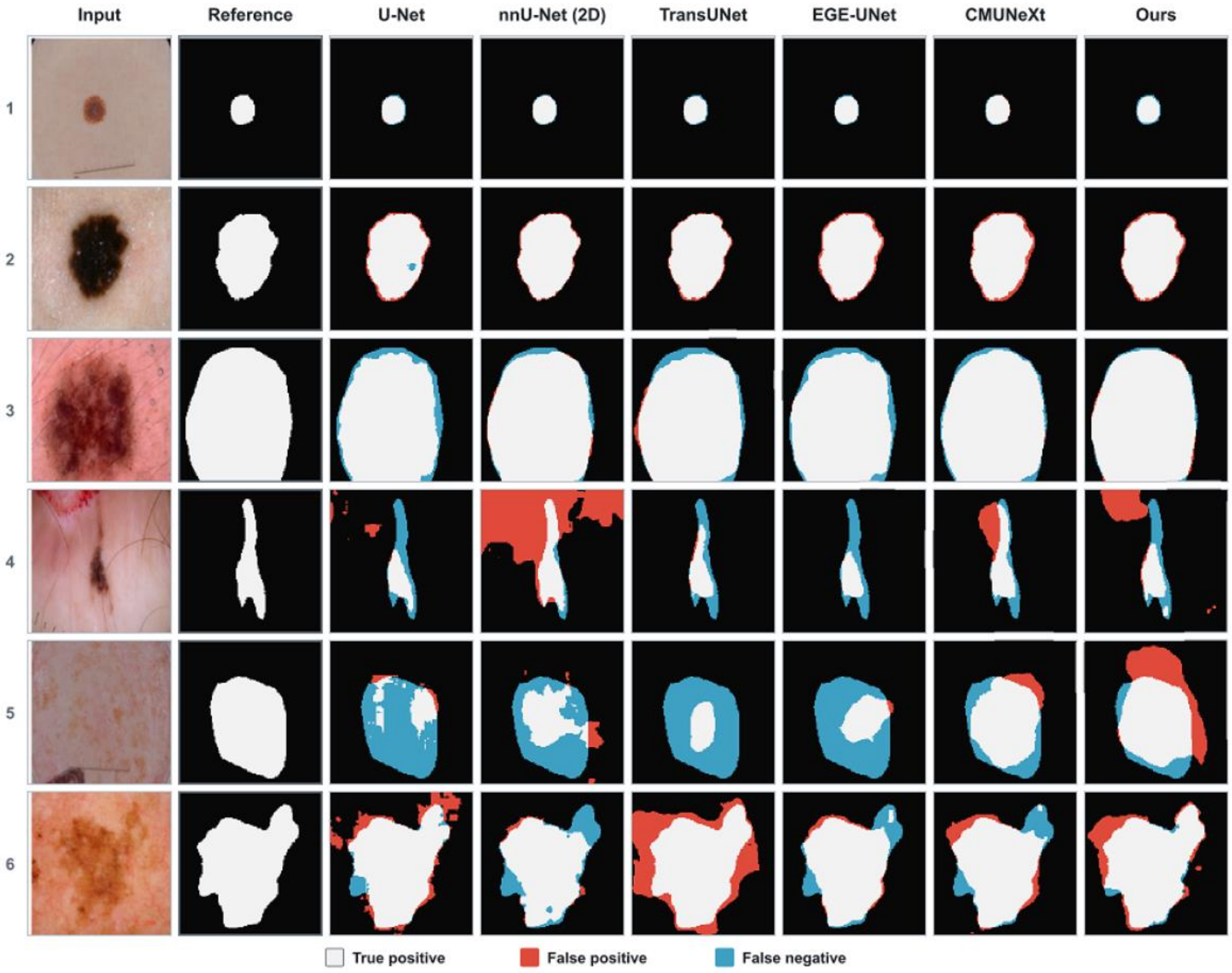

Fig. 4. Qualitative comparison of segmentation results and spatial error patterns on the fixed ISIC 2018 evaluation set.

From left to right, the columns show the original image, the reference mask, and the predictions from U-Net, nnU-Net (2D), TransUNet, EGE-UNet, CMUNeXt, and the proposed method. In the prediction columns, white marks lesion pixels correctly predicted as foreground (true positives, TP), red marks background pixels predicted as foreground (false positives, FP), and blue marks lesion pixels predicted as background (false negatives, FN). Black marks pixels classified as background in both the prediction and the reference mask (true negatives, TN).

In samples 1 – 3, the methods located the main lesion regions similarly, with most differences concentrated along the lesion boundaries. Samples 4 – 6 contain elongated structures, low contrast, or irregular contours and show more extensive false-positive and false-negative regions. The proposed method showed fewer missed lesion regions and smaller boundary deviations in some examples. Local oversegmentation remained visible in samples 4 and 5, illustrating the difficulty of delineating lesions with complex boundaries or low contrast.

## 5. Discussion

On the primary ISIC 2018 task, the proposed method achieved the highest mean Dice and foreground IoU and the lowest mean MAE and HD95 under the evaluated configurations. Compared with nnU-Net (2D), the strongest baseline in this comparison, the proposed method had mean Dice and foreground IoU scores that were 1.19 and 1.90 percentage points higher, respectively. Mean MAE was 0.0447, compared with 0.0541 for nnU-Net, and mean HD95 was 3.71 pixels lower.

The full model outperformed the parameter-matched adapter at the same reported trainable parameter count, supporting a contribution from the adaptation design. The branch-specific MLP experts learn separate feature transformations for the original image and pseudo-depth branches. The shared spatial experts use deformable convolution, Haar wavelet processing, and spatial attention to model spatial structures common to both branches. The configurations using either expert type alone had lower mean Dice and foreground IoU and higher mean MAE and HD95 than the full model. This pattern suggests that the two expert types may play complementary roles in feature adaptation.

Pseudo-depth provides an auxiliary representation of image structure estimated from the original image. In the comparison using the same two-branch architecture, providing the pseudo-depth map to the second branch yielded higher mean Dice and foreground IoU and lower mean MAE and HD95 than providing a copy of the original image.

Bidirectional channel fusion uses one-sided spectral correlations to estimate cross-branch channel weights. Because each attention head applies the same real-valued weight matrix at every frequency bin, weighting the value spectra and then applying the inverse transform is equivalent to mixing the spatial value channels with that matrix. Compared with the spatial-domain channel interaction variant in Table 4, estimating the channel weights from one-sided spectra yielded mean Dice and foreground IoU scores that were 0.57 and 0.95 percentage points higher, respectively, and a mean HD95 that was 1.15 pixels lower.

For the breast ultrasound, endoscopic polyp, and compiled CT tasks, we trained models separately for each task. The results characterize the framework’s performance under different imaging modalities, target sizes, and annotation conventions. In the compiled CT dataset, the foreground definition varies across masks, so the reported scores quantify agreement with the supplied binary masks.

## 6. Conclusion

We developed a pseudo-depth-assisted medical image segmentation framework with a shared, frozen DINOv2 encoder. Branch-specific experts and shared spatial experts adapt the original image and pseudo-depth representations, and bidirectional channel fusion based on spectral correlations combines features from the two branches. On the fixed ISIC 2018 evaluation set, the framework achieved a Dice score of $(89.74 \pm 0.32)\%$ and an HD95 of $(20.39 \pm 0.75)$ pixels. Compared with nnU-Net (2D), the strongest baseline in this evaluation, the mean Dice score was 1.19 percentage points higher and the mean HD95 was 3.71 pixels lower.

The full model outperformed the parameter-matched adapter at the same reported trainable parameter count. Using both expert types also yielded better mean performance than using either type alone. The ablations with the original image in both branches and with spatial-domain channel interaction supported the use of pseudo-depth as an auxiliary representation and spectral correlations to estimate cross-branch channel weights. The supplementary experiments characterized the framework’s performance when trained separately for breast lesion segmentation in ultrasound images, endoscopic polyp segmentation, and exploratory binary foreground segmentation on the compiled CT dataset.

Future work will assess generalization to new data sources using external evaluation sets that are independent of the development data at the patient level. To assess practical feasibility, we will examine the reliability of the pseudo-depth representation, expert routing behavior, and the computational cost of dual-branch encoding and inference.

## References

[1] Isensee F, Jaeger P F, Kohl S A A, Petersen J, Maier-Hein K H. nnU-Net: a self-configuring method for deep learning-based biomedical image segmentation. Nature Methods, 2021, 18: 203–211. DOI: 10.1038/s41592-020-01008-z.

[2] Ma J, He Y, Li F, Han L, You C, Wang B. Segment anything in medical images. Nature Communications, 2024, 15: 654. DOI: 10.1038/s41467-024-44824-z.

[3] Oquab, M.; Darcet, T.; Moutakanni, T.; et al. DINOv2: Learning Robust Visual Features without Supervision. Transactions on Machine Learning Research 2024.

[4] Wu J, Wang Z, Hong M, et al. Medical SAM adapter: Adapting segment anything model for medical image segmentation. Medical Image Analysis, 2025, 102: 103547. DOI: 10.1016/j.media.2025.103547.

[5] Sajjad Z, Shaukat F, Mir J. U-DFA: A Unified DINOv2-Unet with Dual Fusion Attention for Multi-Dataset Medical Segmentation. arXiv preprint, 2025, arXiv:2510.00585. DOI: 10.48550/arXiv.2510.00585.

[6] Yang L, Kang B, Huang Z, et al. Depth Anything V2. Advances in Neural Information Processing Systems, 2024, 37.

[7] Zheng Z, Wu C, Wang W, Jin Y, Jia X. Polyp-DAM: Polyp segmentation via depth anything model. arXiv preprint, 2024, arXiv:2402.02298. DOI: 10.48550/arXiv.2402.02298.

[8] Liu J, Lin J, Zhou X, Cong R, Liu D, Liu Z. M4-SAM: Multi-Modal Mixture-of-Experts with Memory-Augmented SAM for RGB-D Video Salient Object Detection. In: Proceedings of the IEEE/CVF Conference on Computer Vision and Pattern Recognition. 2026: 24970–24979.

[9] Shao M, Wang Z, Duan H, et al. Rethinking Brain Tumor Segmentation From the Frequency Domain Perspective. IEEE Transactions on Medical Imaging, 2025, 44(11): 4536 – 4553. DOI: 10.1109/TMI.2025.3579213.

[10] Yan S, Yu Z, Primiero C, et al. A multimodal vision foundation model for clinical dermatology. Nature Medicine, 2025, 31: 2691 – 2702. DOI: 10.1038/s41591-025-03747-y.

[11] Gong S, Zhong Y, Ma W, et al. 3DSAM-adapter: Holistic adaptation of SAM from 2D to 3D for promptable tumor segmentation. Medical Image Analysis, 2024, 98: 103324. DOI: 10.1016/j.media.2024.103324.

[12] Zhang, S.; Zhang, Q.; Zhang, S.; et al. A generalist foundation model and database for open-world medical image segmentation. Nature Biomedical Engineering 2026, 10, 1026 – 1041. DOI: 10.1038/s41551-025-01497-3.

[13] Shankaranarayana S M, Ram K, Mitra K, Sivaprakasam M. Fully Convolutional Networks for Monocular Retinal Depth Estimation and Optic Disc-Cup Segmentation. IEEE Journal of Biomedical and Health Informatics, 2019, 23(4): 1417 – 1426. DOI: 10.1109/JBHI.2019.2899403.

[14] Duan S, Yang X, Wang N, Gao X. Lightweight RGB-D Salient Object Detection From a Speed-Accuracy Tradeoff Perspective. IEEE Transactions on Image Processing, 2025, 34: 2529 – 2543. DOI: 10.1109/TIP.2025.3560488.

[15] Li Y, Zhu Z, Zhang Y, Chen Y, Yu Z. Boost the Inference with Co-training: A Depth-guided Mutual Learning Framework for Semi-supervised Medical Polyp Segmentation. Proceedings of the IEEE/CVF Conference on Computer Vision and Pattern Recognition (CVPR), 2025: 10394 – 10403.

[16] Zhang J, Liu H, Yang K, et al. CMX: Cross-Modal Fusion for RGB-X Semantic Segmentation With Transformers. IEEE Transactions on Intelligent Transportation Systems, 2023, 24(12): 14679 – 14694. DOI: 10.1109/TITS.2023.3300537.

[17] Wu J, Li Y, Li J, et al. Multimodal medical endoscopic image analysis via progressive disentangle-aware contrastive learning. Medical Image Analysis, 2026, 111: 104012. DOI: 10.1016/j.media.2026.104012.

[18] Ren P, Jiang C, Sun F, Bai T. Depth-Assisted Camouflaged Object Segmentation via Frequency-Domain Fusion and High-Order Interaction. IEEE Transactions on Multimedia, 2026, 28: 6865 – 6876. DOI: 10.1109/TMM.2026.3668692.

[19] Dai J, Qi H, Xiong Y, et al. Deformable Convolutional Networks. Proceedings of the IEEE International Conference on Computer Vision (ICCV), 2017: 764 – 773.

[20] Woo S, Park J, Lee J Y, Kweon I S. CBAM: Convolutional Block Attention Module. Proceedings of the European Conference on Computer Vision (ECCV), 2018: 3 – 19.

[21] ISIC. ISIC 2018 Challenge—Task 1: Lesion Boundary Segmentation. https://challenge.isic-archive.com/landing/2018/45/ (accessed 10 November 2026).

[22] Al-Dhabyani, W.; Gomaa, M.; Khaled, H.; Fahmy, A. Dataset of breast ultrasound images. Data Brief 2020, 28, 104863. DOI: 10.1016/j.dib.2019.104863.

[23] MedSeg; Jenssen, H.B.; Sakinis, T. MedSeg Covid Dataset 1, Version 2 [Data set]; figshare, 2021. DOI: 10.6084/m9.figshare.13521488.v2.

[24] Ma, J.; Wang, Y.; An, X.; Ge, C.; Yu, Z.; Chen, J.; Zhu, Q.; Dong, G.; He, J.; He, Z.; Cao, T.; Zhu, Y.; Nie, Z.; Yang, X. Toward data-efficient learning: A benchmark for COVID-19 CT lung and infection segmentation. Med. Phys. 2021, 48, 1197 – 1210. DOI: 10.1002/mp.14676.

[25] Fan, D.-P.; Ji, G.-P.; Zhou, T.; Chen, G.; Fu, H.; Shen, J.; Shao, L. PraNet: Parallel Reverse Attention Network for Polyp Segmentation. In Medical Image Computing and Computer Assisted Intervention—MICCAI 2020; Lecture Notes in Computer Science; Springer: Cham, Switzerland, 2020; Volume 12266, pp. 263 – 273. DOI: 10.1007/978-3-030-59725-2_26.

[26] Jha, D.; Smedsrud, P.H.; Riegler, M.A.; Halvorsen, P.; de Lange, T.; Johansen, D.; Johansen, H.D. Kvasir-SEG: A Segmented Polyp Dataset. In MultiMedia Modeling—MMM 2020; Lecture Notes in Computer Science; Springer: Cham, Switzerland, 2020; Volume 11962, pp. 451 – 462. DOI: 10.1007/978-3-030-37734-2_37.

[27] Ronneberger, O.; Fischer, P.; Brox, T. U-Net: Convolutional Networks for Biomedical Image Segmentation. MICCAI 2015, LNCS 9351, 234 – 241. DOI: 10.1007/978-3-319-24574-4_28.

[28] Chen, J.; Mei, J.; Li, X.; et al. TransUNet: Rethinking the U-Net architecture design for medical image segmentation through the lens of transformers. Medical Image Analysis 2024, 97, 103280. DOI: 10.1016/j.media.2024.103280.

[29] Ruan, J.; Xie, M.; Gao, J.; Liu, T.; Fu, Y. EGE-UNet: An Efficient Group Enhanced UNet for Skin Lesion Segmentation. In Medical Image Computing and Computer Assisted Intervention—MICCAI 2023; Lecture Notes in Computer Science; Springer: Cham, Switzerland, 2023; Volume 14223, pp. 481 – 490. DOI: 10.1007/978-3-031-43901-8_46.

[30] Tang, F.; Ding, J.; Quan, Q.; Wang, L.; Ning, C.; Zhou, S.K. CMUNEXT: An Efficient Medical Image Segmentation Network Based on Large Kernel and Skip Fusion. In Proceedings of the 2024 IEEE International Symposium on Biomedical Imaging (ISBI); IEEE, 2024; pp. 1 – 5. DOI: 10.1109/ISBI56570.2024.10635609.

[31] Wu, H.; Chen, S.; Chen, G.; Wang, W.; Lei, B.; Wen, Z. FAT-Net: Feature adaptive transformers for automated skin lesion segmentation. Medical Image Analysis 2022, 76, 102327. DOI: 10.1016/j.media.2021.102327.

[32] Wang, J.; Chen, F.; Ma, Y.; Wang, L.; Fei, Z.; Shuai, J.; Tang, X.; Zhou, Q.; Qin, J. XBound-Former: Toward Cross-Scale Boundary Modeling in Transformers. IEEE Transactions on Medical Imaging 2023, 42(6), 1735 – 1745. DOI: 10.1109/TMI.2023.3236037.

[33] Yuan, F.; Peng, Y.; Huang, Q.; Li, X. A Bi-Directionally Fused Boundary Aware Network for Skin Lesion Segmentation. IEEE Transactions on Image Processing 2024, 33, 6340 – 6353. DOI: 10.1109/TIP.2024.3482864.

[34] Huang, X.; Deng, Z.; Li, D.; Yuan, X.; Fu, Y. MISSFormer: An Effective Transformer for 2D Medical Image Segmentation. IEEE Transactions on Medical Imaging 2023, 42(5), 1484 – 1494. DOI: 10.1109/TMI.2022.3230943.

[35] Shaker, A.; Maaz, M.; Rasheed, H.; Khan, S.; Yang, M.-H.; Khan, F.S. UNETR++: Delving Into Efficient and Accurate 3D Medical Image Segmentation. IEEE Transactions on Medical Imaging 2024, 43(9), 3377 – 3390. DOI: 10.1109/TMI.2024.3398728.

[36] Yang, C.; Zhang, Z. PFD-Net: Pyramid Fourier Deformable Network for medical image segmentation. Computers in Biology and Medicine 2024, 172, 108302. DOI: 10.1016/j.compbiomed.2024.108302.

[37] Mazurowski, M.A.; Dong, H.; Gu, H.; Yang, J.; Konz, N.; Zhang, Y. Segment anything model for medical image analysis: An experimental study. Medical Image Analysis 2023, 89, 102918. DOI: 10.1016/j.media.2023.102918.

[38] Huang, Y.; Yang, X.; Liu, L.; et al. Segment anything model for medical images? Medical Image Analysis 2024, 92, 103061. DOI: 10.1016/j.media.2023.103061.

[39] Chen, C.; Miao, J.; Wu, D.; et al. MA-SAM: Modality-agnostic SAM adaptation for 3D medical image segmentation. Medical Image Analysis 2024, 98, 103310. DOI: 10.1016/j.media.2024.103310.

[40] Liu, J.; Yang, H.; Zhou, H.-Y.; Yu, L.; Liang, Y.; Yu, Y.; Zhang, S.; Zheng, H.; Wang, S. Swin-UMamba†: Adapting Mamba-Based Vision Foundation Models for Medical Image Segmentation. IEEE Transactions on Medical Imaging 2025, 44(10), 3898 – 3908. DOI: 10.1109/TMI.2024.3508698.